\documentclass{article}

\usepackage{arxiv}

\usepackage[utf8]{inputenc} % allow utf-8 input
\usepackage[T1]{fontenc}    % use 8-bit T1 fonts
\usepackage{hyperref}       % hyperlinks
\usepackage{url}            % simple URL typesetting
\usepackage{booktabs}       % professional-quality tables
\usepackage{amsfonts}       % blackboard math symbols
\usepackage{nicefrac}       % compact symbols for 1/2, etc.
\usepackage{microtype}      % microtypography
\usepackage{graphicx}
\usepackage{natbib}
\usepackage{doi}

\usepackage{amsmath,amssymb}
\usepackage{multirow}
\usepackage{xcolor}
\usepackage{tikz}
\usepackage{cleveref}
\usepackage{placeins}
\usetikzlibrary{positioning,arrows.meta}

\newcommand{\code}[1]{\texttt{#1}}

\title{End-to-end Optical Music Recognition on handwritten archival music: first results with Zeus and MuSViT}

\author{\href{https://orcid.org/0009-0000-8935-3539}{\includegraphics[scale=0.06]{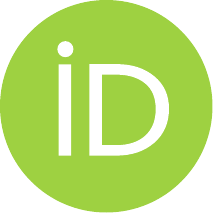}\hspace{1mm}Ondřej Boška},
    \href{https://orcid.org/0000-0001-6503-3442}{\includegraphics[scale=0.06]{orcid.pdf}\hspace{1mm}Jiří Mayer},
	\href{https://orcid.org/0000-0002-9207-567X}{\includegraphics[scale=0.06]{orcid.pdf}\hspace{1mm}Jan Hajič jr.} \\
	Institute of Formal and Applied Linguistics (ÚFAL)\\
	Faculty of Mathematics and Physics, Charles University\\
	Prague, Czech Republic\\
	\texttt{hajicj@ufal.mff.cuni.cz} \\
}

\renewcommand{\shorttitle}{End-to-end Optical Music Recognition on handwritten archival music}

\hypersetup{
pdftitle={End-to-end Optical Music Recognition on handwritten archival music: first results with Zeus and MuSViT},
pdfsubject={cs.CV},
pdfauthor={Ondřej Boška, Jiří Mayer, Jan Hajič jr.},
pdfkeywords={},
}

\begin{document}
\maketitle

\begin{abstract}
	Optical Music Recognition has recently made considerable progress, but none of it was measured on real-world musical manuscripts that make up most of written musical heritage.
    We present a first state of the art on the new Dolores and OmniOMR datasets of musical manuscripts, which finally enables OMR to directly measure its progress in this challenging domain. Experimenting with the recently released MuSViT foundational model for sheet music as the encoder and the attention-based Zeus decoder across configurations of fine-tuning, data augmentation, and label smoothing, we reach OMR-NED of 12.94 on Dolores and 27.61 on OmniOMR. We fully expect these results to be superseded soon, but they should serve as a strong baseline for further progress in OMR.
\end{abstract}

\section{Introduction}

We tackle the ``last frontier'' of Optical Music Recognition (OMR) \citep{castellanosDeepLearningForOMRReview2027}: large, diverse handwritten archival collections, the most difficult class of notation documents and, at the same time, the most important for cultural heritage applications of OMR. We combine two recent breakthroughs in OMR: the newly released MusiCorpus v1.0 datasets Dolores and OmniOMR, which finally bring extensive ground truth for real-world musical manuscripts \citep{torras2026musicorpus} together with a data model for pooling further OMR datasets, and the foundational vision encoder for sheet music images MuSViT \citep{penarrubiaMusvitFoundationModel2026}, trained on approx.\ 10\,M page images from the complete IMSLP database, to set a new state of the art for musical manuscripts.

\citet{torras2026musicorpus} report some baseline results, but these do not use the best available OMR models and are only computed from the subset of monophonic staves. So, the state of the art for handwritten data has not yet been established. Normally, one would expect that on the handwritten data, results would be substantially worse than what has been reported on scanned datasets of printed sheet music (OLiMPiC, \citealp{mayerPracticalEndToEnd2023}; Polish Scores and Mozarteum, \citealp{penarrubiaMusvitFoundationModel2026}), as indicated by preliminary results \citep{mayerRealWorldManuscriptsSyntheticData2026}, but we do expect MuSViT to narrow this gap between the printed and manuscript domain considerably, given that the IMSLP database on which it was trained contains many manuscripts from the SLUB library (Dresden).

This is a short experimental report that provides initial results on real-world manuscript data and establishes a new provisional state of the art for further, more complex systems to surpass. Given the impact of these resources, we fully expect to be outperformed within a few months; however, we believe there is value in providing experimental results that show the impact of these two major contributions to OMR in the context of the rest of the field.

In \cref{sec:related_work}, we briefly review related work. \Cref{sec:architecture} describes the models. \Cref{sec:data} then describes the experimental setup -- data, encoding, evaluation, and further details. In \cref{sec:experiments}, we report individual experimental results, and discuss them in \cref{sec:conclusion}.

\section{Related work}
\label{sec:related_work}

\paragraph{Handwritten OMR.}
Handwritten scores have long been the hardest documents for OMR~\citep{calvo-zaragozaUnderstandingOpticalMusic2021}. Early datasets
such as CVC-MUSCIMA~\citep{fornesCVCMUSCIMAGroundTruth2012} and MUSCIMA++~\citep{hajicMUSCIMADatasetHandwritten2017} contain modern handwritten
copies and were used mainly for staff removal and symbol detection. End-to-end transcription of staff images into
symbol sequences was introduced with CRNN-CTC models on printed monophonic music~\citep{calvo-zaragozaEndtoEndNeuralOptical2018}, then applied
to handwritten music~\citep{baroOpticalMusicRecognition2019} and extended to attention-based sequence-to-sequence models~\citep{torrasIntegrationLanguageModels2021a,riosvila2024smt,rios-vilaEndtoEndFullPageOptical2026}.
The main obstacle has remained the scarcity of real annotated manuscripts, which earlier work addressed with
synthetic handwritten data~\citep{mayer2021mashcima,mayerSmashcimaFullPageHandwritten2025,mayerRealWorldManuscriptsSyntheticData2026}.

\paragraph{Zeus.}
Zeus~\citep{mayerPracticalEndToEnd2023} is an end-to-end model for pianoform music, introduced together with the
Linearized MusicXML (LMX) encoding and the OLiMPiC dataset. It pairs a CNN-BiLSTM encoder with an attention-based
LSTM decoder (\cref{sec:zeus}) and is lighter than the Transformer-based Sheet Music Transformer~\citep{riosvila2024smt},
while reaching comparable accuracy~\citep{kimDatasetBenchmarkOMRQuartets2026}. \citet{mayerRealWorldManuscriptsSyntheticData2026} applied
Zeus to real piano manuscripts from the Moravian Library: pre-training on OLiMPiC, then on synthetic manuscript-like
data, before fine-tuning on a small in-domain set lowered the SER from 41.3 to 33.2.

\paragraph{Datasets and previous results.}
Most OMR transcription benchmarks are typeset or rendered. On these, reported staff-level SER is often below 1\,\%
(PrIMuS, Camera-PrIMuS), and 2--5\,\% on pianoform GrandStaff systems~\citep{castellanosDeepLearningForOMRReview2027}. Handwritten
benchmarks are fewer and smaller, and they mostly cover mensural notation (Capitan, Guatemala) or monophonic folk
songs (FMT); on handwritten common notation, reported SER on MUSCIMA++ ranges from 25.1 to
54.5\,\%~\citep{baroOpticalMusicRecognition2019,mayer2021mashcima}. On scanned OLiMPiC GrandStaff systems, Zeus reaches 17.7
SER~\citep{mayerPracticalEndToEnd2023}. Dolores and OmniOMR~\citep{torras2026musicorpus}, with 1,309 pages in total, are the
largest handwritten datasets to date. However, to our knowledge, no end-to-end transcription results on the full datasets (including polyphonic staves) have been published yet.

\paragraph{MuSViT.}
MuSViT~\citep{penarrubiaMusvitFoundationModel2026} is a recent foundation vision encoder for sheet music: a ViT
(12 layers, $d{=}768$, about 85\,M parameters; the light variant has $d{=}384$ and about 25\,M) pre-trained as a
masked autoencoder~\citep{he2022mae}, first on synthetic DeepScoresV2 crops and then on 9.7\,M IMSLP pages. Its
authors evaluate it on full-page and staff-level recognition, symbol detection and difficulty classification,
outperforming general-purpose encoders such as DINOv3 and Qwen3-VL. It achieves the lowest reported full-page SER
on the printed Mozarteum and Polish Scores datasets~\citep{castellanosDeepLearningForOMRReview2027}. For staff-level recognition on printed and
handwritten mensural and common-notation datasets, the authors fine-tune it with LoRA under a BiLSTM-CTC head and
come within 0.6 SER of the state of the art on average. 

\section{Models}
\label{sec:architecture}

\begin{figure}[t]
\centering
\resizebox{0.95\linewidth}{!}{%
\begin{tikzpicture}[
    node distance=6mm and 6mm,
    box/.style={draw, rounded corners=2pt, minimum height=9mm, minimum width=22mm, align=center, font=\small},
    old/.style={box, fill=black!8},
    new/.style={box, fill=green!25},
    arr/.style={-{Latex[length=2mm]}, thick},
]
    \node[font=\small\bfseries, anchor=east] (lz) {Zeus};
    \node[box, right=of lz] (iz) {staff image};
    \node[old, right=of iz] (ez) {CNN + BiLSTM};
    \node[old, right=30mm of ez] (dz) {LSTM decoder\\+ attention};
    \node[box, right=of dz, minimum width=14mm] (oz) {LMX};
    \draw[arr] (iz) -- (ez);
    \draw[arr] (ez) -- (dz);
    \draw[arr] (dz) -- (oz);

    \node[box, below=14mm of iz] (im) {staff image};
    \node[font=\small\bfseries, anchor=east, left=of im] (lm) {MuSViT+Zeus};
    \node[new, right=of im] (em) {MuSViT};
    \node[new, right=5mm of em, minimum width=18mm] (am) {adapter};
    \node[old] (dm) at (dz |- im) {LSTM decoder\\+ attention};
    \node[box, minimum width=14mm] (om) at (oz |- im) {LMX};
    \draw[arr] (im) -- (em);
    \draw[arr] (em) -- (am);
    \draw[arr] (am) -- (dm);
    \draw[arr] (dm) -- (om);

    \node[font=\footnotesize, text=black, below=1mm of am] {linear + BiLSTM};
    \node[font=\footnotesize, below=1mm of dm] {unchanged};
\end{tikzpicture}%
}
\caption{The Zeus model and our MuSViT+Zeus model.}
\label{fig:overview}
\end{figure}
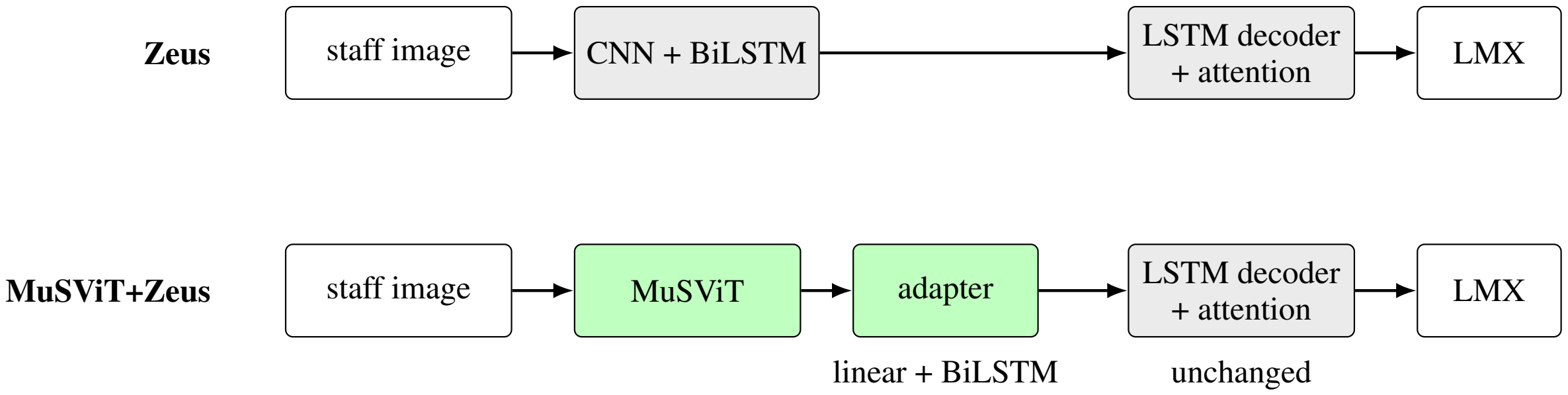

Both the original Zeus and MuSViT+Zeus models are attention-based encoder--decoder models that read a single staff image and emit a
sequence of Linearized MusicXML (LMX) tokens~\citep{mayerPracticalEndToEnd2023}. Our model keeps the decoder of Zeus
unchanged and replaces its encoder, trained from scratch, with the pre-trained MuSViT vision transformer
(\cref{fig:overview}).

\subsection{Zeus}
\label{sec:zeus}
We use Zeus in the single-staff setting of~\citet{mayerRealWorldManuscriptsSyntheticData2026}, whose architecture follows the
original model of~\citet{mayerPracticalEndToEnd2023}. Its encoder reduces a grayscale staff image of fixed height and variable
width with a stack of residual convolutional blocks, flattens each column of the resulting feature map into one timestep, and contextualizes the sequence with bidirectional LSTM layers. An
autoregressive LSTM decoder with additive Bahdanau attention~\citep{bahdanau2015} over the encoder outputs generates
the LMX tokens. The whole model is trained from scratch.

The single-staff variant resizes input images to a fixed height of 96\,px. Its convolutional encoder has three downsampling stages (32, 64 and 128 channels, two residual blocks each). Each encoder time step covers 16\,px of image width. The encoder ends with two residual BiLSTM layers of model dimension 192. The decoder is a single LSTM layer with attention, also of dimension 192. The model has about 7.0\,M parameters.

The original Zeus is implemented in TensorFlow. To combine its decoder with MuSViT, a PyTorch model, we re-implemented Zeus in PyTorch based on the implementation from~\citet{kimDatasetBenchmarkOMRQuartets2026}. The data conversion and SER computation are taken over from the original code.

\subsection{MuSViT+Zeus}
\label{sec:ours}

In our experiments, we do not use Zeus alone: instead of its encoder stack, which has to be trained from scratch, we use the MuSViT foundational model for images of sheet music.

\subsubsection{MuSViT backbone}
\label{sec:musvit}
MuSViT~\citep{penarrubiaMusvitFoundationModel2026} is a Vision Transformer~(ViT)~\citep{dosovitskiy2021vit} pre-trained as a masked
autoencoder~\citep{he2022mae} on music score pages. We use only its encoder, loaded as a plain Hugging Face
\code{ViTModel}. Its input is a $1024{\times}1024$ RGB page, with $16{\times}16$ patches, resulting in a $64 \times64$ patch grid. It is offered in two variants: \code{PRAIG/musvit} (768-dimensional patch features, 88.8\,M parameters) and \code{PRAIG/musvit-light} (384-dimensional patch features, 23.2\,M parameters). Unless stated otherwise, we use the full \code{PRAIG/musvit}.

\subsubsection{Feeding staves to a page-level ViT}
\label{sec:input-modes}
MuSViT expects a square page, but a staff is thin and wide. We resize all our staff images to have a fixed 96\,px height. This height follows the single-staff Zeus and is configurable. We then consider two input modes:
\begin{description}
  \item[Canvas.] The staff's width is resized to 1024\,px while keeping the 96\,px height. It is then pasted at the top of a white $1024{\times}1024$ canvas, and the full canvas is encoded. Only the top $6$ ($96/16$) patch rows, which cover the staff, are kept: a $6 \times 64 \times 768$ grid.
  \item[Interpolate.] The staff band alone is encoded with interpolated position embeddings: 384 patches at $96{\times}1024$, i.e. about \ $11\times$ fewer.
\end{description}

Whenever the backbone is fine-tuned, we use the interpolate mode: it is far cheaper, and it is what the MuSViT authors recommend. The canvas mode is used only with a frozen backbone; in that case, the backbone features do not change during training, so in the initial experiments we precomputed them once for all staves to make training faster (\cref{sec:experiments}).

\subsubsection{From patch grid to decoder input}
\label{sec:layout}
\label{sec:adapter}
For a staff image of width $W$, the backbone outputs a grid of $96/16 = 6$ rows and $W/16$ columns of
768-dimensional patch features. Analogously to the column flattening in the Zeus encoder, we turn each patch column
into one time step by concatenating its six rows. This gives a sequence of $W/16$ vectors of size
$D_\mathrm{in} = 6 \cdot 768 = 4608$ and keeps the vertical position of each symbol, which encodes its pitch.

A small adapter maps this sequence to the decoder dimension $d = 256$. It consists of a linear projection followed by
LayerNorm, GELU and dropout of 0.2, and one BiLSTM layer whose two directions are summed, with a residual connection
around it and a final LayerNorm. The adapter has 2.23\,M trainable parameters (1.64\,M with MuSViT-Light, whose
features have 384 dimensions).

\subsubsection{Decoder}
\label{sec:decoder}
The decoder has the architecture of the Zeus decoder (\cref{sec:zeus}), with model dimension $d = 256$ instead of
192: a single-layer autoregressive LSTM with additive attention~\citep{bahdanau2015}. At step $t$, the attention
query is the previous LSTM state $[h_{t-1}; c_{t-1}]$, the scores are
$v^\top \tanh(W_e\,\mathrm{enc} + W_s[h_{t-1};c_{t-1}])$ with attention size $d$, and padded encoder positions are
masked out. The LSTM input is the embedding of the previous token concatenated with the attention context,
$[e(y_{t-1}); a_t]$, and its state is initialized with zeros. A linear projection of $h_t$ gives the output
distribution over the vocabulary, which contains all LMX tokens of the combined training split plus BOS, EOS, PAD
and UNK. As in Zeus, the decoder has no dropout; all dropout is in the encoder. The model is trained with teacher
forcing and token-level cross-entropy, ignoring padding. At inference, we decode greedily up to $1.2\times$ the
length of the longest training transcription.

\subsubsection{Fine-tuning the backbone}
\label{sec:finetuning}
The backbone either stays frozen or is fine-tuned together with the adapter and the decoder. When fine-tuned, it is
kept frozen (in eval mode, without gradients) for the first 20 epochs, so that the adapter and decoder first learn
from its features. It is then unfrozen with a linear learning-rate warm-up over 5 epochs, updated every step. The
backbone has its own parameter group with a peak learning rate of $10^{-5}$ for full fine-tuning and
$3\cdot10^{-4}$ for LoRA, following the same cosine schedule as the rest of the model (peak $10^{-3}$). In full
fine-tuning, all ViT weights are trained. For LoRA~\citep{hu2022lora}, we use the settings of the MuSViT staff-level
OMR experiments: adapters on the attention Q/K/V projections, rank 8, $\alpha{=}16$, dropout 0.1 and rank-stabilized
scaling $\alpha/\sqrt{r}$~\citep{kalajdzievski2023rslora}. The backbone runs under bfloat16 autocast to speed up
training.

% =====================================================================================================================

\section{Experiment setup}
\label{sec:data}

In this section, we describe the experiment setup: our datasets, their splits, the encoding, data augmentation schemes, the training procedure, and evaluation metrics.

\subsection{Datasets}

\begin{figure}
    \centering
    \includegraphics[width=1.0\linewidth]{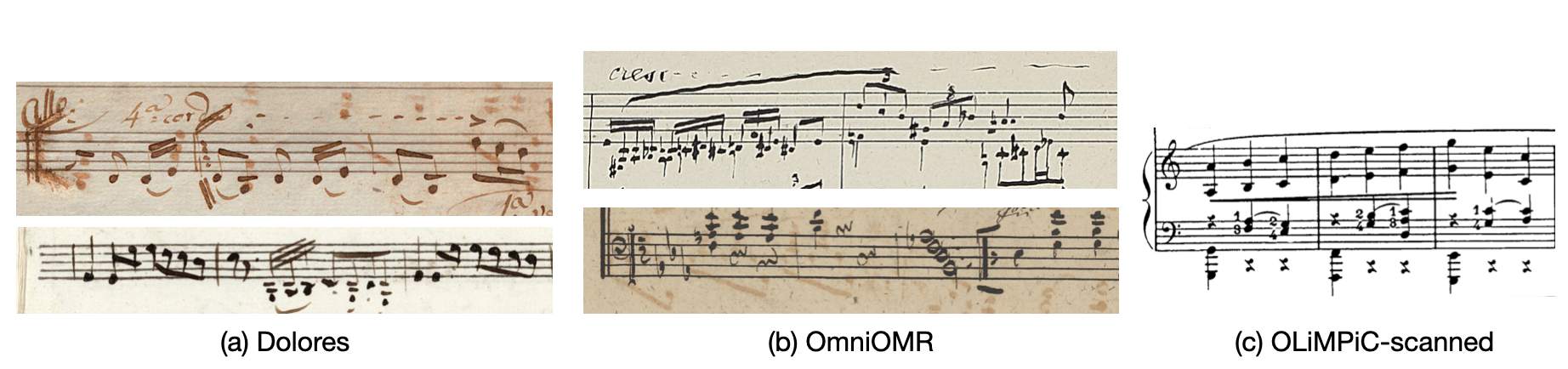}
    \caption{Examples of sheet music present in the datasets we use: the Dolores and OmniOMR real-world musical manuscripts, and the OLiMPiC dataset, where we render the images from its MusicXML ground truth.}
    \label{fig:data}
\end{figure}

For handwritten archival music, we use two datasets in the MusiCorpus format~\citep{torras2026musicorpus}, Dolores and OmniOMR. Even with this, handwritten data is still limited, so we also train on the synthetic part of OLiMPiC~\citep{mayerPracticalEndToEnd2023}, a larger set of clean printed scores. Examples are shown in \cref{fig:data}. The scanned version of OLiMPiC is used only for testing. All datasets are used as staff-level crops.

\begin{description}
  \item[Dolores] (CVC UAB). 1,209 pages of handwritten music. A corpus consisting predominantly of works by Catalan composers, covering compositions from 1700 to 1950. CC BY-NC-SA 4.0.
  \item[OmniOMR] (ÚFAL MFF UK). 100 pages of mostly handwritten music (18th--20th c.) from the Moravian Library in Brno. CC BY-NC-SA 4.0.
  \item[OLiMPiC]~\citep{mayerPracticalEndToEnd2023}. Pianoform music from IMSLP. The \emph{synthetic} part is rendered from MusicXML; the \emph{scanned} part contains real scans of the same scores as the synthetic dev/test sets and is used for evaluation only. Originally GrandStaff systems, split into individual staves for this work: the image is cut into the upper two-thirds and the lower two-thirds of the GrandStaff crop, so the two overlap in the middle third. A staff image therefore contains its staff rather than being a tight crop of it.
\end{description}

\subsection{Splits}
We use the official default page-level splits of each dataset.
Unless stated otherwise, we train on the training splits of Dolores and OmniOMR \citep{torras2026musicorpus}
and OLiMPiC-synthetic \citep{mayerPracticalEndToEnd2023}. During training, we use the validation set of OmniOMR for early stopping.

\begin{table}[t]
  \centering
  \caption{Dataset sizes in the default splits. Staves are those that remain after conversion to LMX
  (\cref{sec:conversion}); staves before conversion in parentheses.}
  \label{tab:datasets}
  \begin{tabular}{lrrrr}
    \toprule
    Dataset & & Train & Validation & Test \\
    \midrule
    \multirow{2}{*}{Dolores}
      & Pages  & 724 & 186 & 299 \\
      & Staves & 6,294 (6,376) & 1,558 (1,615) & 2,357 (2,404) \\
    \midrule
    \multirow{2}{*}{OmniOMR}
      & Pages  & 60 & 20 & 20 \\
      & Staves & 695 (698) & 218 (226) & 257 (260) \\
    \midrule
    \multirow{2}{*}{OLiMPiC synthetic}
      & Pages  & 4,107 & -- & -- \\
      & Staves & 24,197 & -- & -- \\
    \midrule
    \multirow{2}{*}{OLiMPiC scanned}
      & Pages  & -- & -- & 389 \\
      & Staves & -- & -- & 2,394 \\
    \bottomrule
  \end{tabular}
\end{table}

\subsection{Encoding: LMX}
\label{sec:conversion}

To tokenize MusicXML, we use the LMX encoding \citep{mayerPracticalEndToEnd2023}. 

Each staff's MusicXML is converted to LMX with the original Zeus conversion code.
Most importantly, \emph{header normalization} is performed: an invisible header clef is replaced by a G clef, an invisible key signature by C major, and an invisible time signature is removed. The model thus transcribes what is printed on the staff. The ground truth for MusicXML-level evaluation is normalized the same way.

Staves that cannot be converted (mostly invisible mid-staff clefs) are skipped: this concerns about 1--3\,\% of them (\cref{tab:datasets}).

\subsection{Augmentation}
\label{sec:augmentation}
We use the Zeus augmentation pipeline; each filter is applied with probability 0.5:
\begin{description}
  \item[Light:] horizontal shift $\leq 8$\,px, rotation $\leq 1^\circ$, vertical shift $\leq 4$\,px.
  \item[Strong] (as in the original Zeus experiments by \citealt{mayerPracticalEndToEnd2023}): light + dilation/erosion, boundary noise, global noise, contrast and brightness.
\end{description}

\subsection{Training procedure}
\label{subsec:training}

We use the Adam optimizer, with learning rate $10^{-3}$ and cosine decay, batch size 32, gradient-norm clipping 1.0, and seed 42. The checkpoint with the lowest validation SER is used for testing. Validation SER is computed every 10 epochs on the OmniOMR validation set, the more varied of the two handwritten datasets. There are two exceptions: the experiments trained on handwritten data only (\cref{sec:exp-zeus-hw,sec:exp-frozen}) validate on both Dolores and OmniOMR, and the label smoothing runs
(\cref{sec:exp-ls}), from which our final model comes, are validated after every epoch. All runs are computed on a cluster with two NVIDIA L4s and 16 NVIDIA A16s. When training times are present in a results table, all experiments ran on the same machine and with the same GPU.

\subsection{Evaluation metrics}
\label{subsec:evaluation}

We report experiment results in terms of the Symbol Error Rate (SER), and for the main results we also compute OMR-NED.

\begin{itemize}
  \item \textbf{SER}: edit distance between predicted and gold LMX token sequences, summed over the test set and divided
        by the number of gold tokens.
  \item \textbf{OMR-NED}~\citep{martinez-sevillaSheetMusicBenchmark2025b}: the predicted LMX is converted to MusicXML and compared with
        the gold MusicXML; predictions that cannot be converted count as fully wrong. Computed against the gold with
        normalized headers (\cref{sec:conversion}). We compute it at the corpus level, analogously to SER: for every
        test staff, musicdiff gives the edit distance between the predicted and gold score and the number of symbols
        of both; the edit distances are summed over the test set and divided by the summed symbol counts of the gold
        and predicted scores. A missing or unreadable prediction is scored as an empty score, so all its gold symbols
        count as errors.
\end{itemize}
Both are reported in \% (0--100); lower is better.

\section{Experiments and their individual results}
\label{sec:experiments}

In this section, we present the sequence of experiments we have performed and their individual findings.

\subsection{Experiment 0a: Zeus on handwritten data only}
\label{sec:exp-zeus-hw}

To our knowledge, Zeus has not yet been evaluated on Dolores and OmniOMR data in any publication. We therefore first train it from scratch (\cref{sec:zeus}) on the handwritten data alone: the training splits of Dolores and OmniOMR, with the
\textit{light} augmentation, for 300 epochs. This gives a first reference for how an established end-to-end model
performs on the difficult handwritten data. The results of this and the next two experiments are shown in \cref{tab:exp-zeus}.

\begin{table}[t]
  \centering
  \caption{Zeus trained from scratch (Experiments 0a and 0b) and the Zeus decoder on frozen MuSViT features with canvas input (Experiment 1). Reporting test SER (\%).}
  \label{tab:exp-zeus}
  \resizebox{\linewidth}{!}{%
  \begin{tabular}{llllcccc}
    \toprule
    Exp. & Model & Training data & Augm. & Dolores & OmniOMR & OLiMPiC & Training time \\
    \midrule
    0a & Zeus & Dolores+OmniOMR & light & 22.77 & 48.70 & -- & 14\,h \\
    0b & Zeus & Dolores+OmniOMR+OLiMPiC & strong & \textbf{16.52} & \textbf{25.45} & 14.94 & 48\,h \\
    1 & MuSViT+Zeus (frozen encoder) & Dolores+OmniOMR & none & 24.99 & 37.98 & -- & 5\,h \\
    \bottomrule
  \end{tabular}}
\end{table}

\textbf{Findings.} This experiment illustrates the difficulty of the handwritten domain. Without additional data, there is a large gap between the results obtained by Zeus on scanned prints \citep{mayerPracticalEndToEnd2023} and on the new manuscript data, as indicated already by earlier experiments on a small sample of manuscripts \citep{mayerRealWorldManuscriptsSyntheticData2026}.

\subsection{Experiment 0b: Zeus with OLiMPiC}
\label{sec:exp-zeus-olimpic}

Since training from scratch on handwritten data alone can be too hard, we add the synthetic part of OLiMPiC to the
training data and, as in the original Zeus setup, apply the \textit{strong} augmentation to all input images. Everything
else is the same as in Experiment 0a, except that the model is trained for 600 epochs.

\textbf{Findings.} Compared with Experiment 0a, the SER drops from 22.77 to 16.52 on Dolores and from 48.70 to 25.45 on OmniOMR (\cref{tab:exp-zeus}). Mixing in data from the printed domain (in this case, born-digital images rendered with MuseScore from the OLiMPiC MusicXML ground truth \citep{mayerPracticalEndToEnd2023}) has significantly improved the model's ability to learn also the more difficult manuscript domain. This tracks well with what is known from research on ``universal OMR'' \citep{martinez-sevillaTowardsUniversalOMR2024,kurek2026foundationalmodelrecognisingdiastematic}: mixing datasets helps. When using more data, even out-of-domain, the gap between manuscript and printed domains has narrowed substantially. However, handwritten music -- as expected -- remains more difficult, especially as the worse results on OmniOMR show that the similar performance between Dolores manuscripts and OLiMPiC scanned scores is domain-specific to Dolores data.

\subsection{Experiment 1: Frozen MuSViT features}
\label{sec:exp-frozen}

The extant limitations related to domain adaptation and data size could be mitigated by using MuSViT as the encoder rather than Zeus's own convolutional stack trained from scratch. MuSViT has been trained on a highly diverse set of approximately 10\,M pages available through IMSLP. In the following experiments, we expect to outperform this result by incorporating MuSViT as the encoder.

We begin replacing the Zeus encoder with MuSViT in the cheapest setting. We take the OmniOMR and Dolores datasets (not OLiMPiC), compute features for all staves in them, and store them. Like in Experiment 0a, we train only on handwritten data, which reduces the total amount of data (and also speeds up the experiments). The data are fed into MuSViT in \textit{canvas} mode, and the adapter and decoder are then trained on these precomputed features for 300 epochs. Since the features are precomputed, no augmentation is applied.\footnote{Note that precomputing the features of OmniOMR and Dolores took slightly over an hour, and the features took around 6GB on disk.} We compare this model with the two Zeus models of Experiments 0a and 0b, in which both the encoder and the decoder are trained.

\textbf{Findings.} From the results in \cref{tab:exp-zeus}, we can see that even when the ViT model is frozen, the decoder is able to learn enough to beat Zeus trained on the same handwritten data (Experiment 0a) on the OmniOMR test set and come close on the Dolores test set. However, Zeus with the added OLiMPiC data (Experiment 0b) outperforms using the frozen MuSViT features by a wide margin. While MuSViT has seen all the pages it possibly could in self-supervised pre-training, this still clearly does not suffice by itself.

\subsection{Experiment 2: Fine-tuning MuSViT with augmented data}
\label{sec:exp-augment}

Next, to bridge the gap between Zeus trained with OLiMPiC (Experiment 0b) and the MuSViT+Zeus model, we enable fine-tuning of the MuSViT backbone. We fine-tune the backbone using LoRA, as the authors of MuSViT use it in their staff-level recognition experiments \citep{penarrubiaMusvitFoundationModel2026}. The reasoning is that, with training only on individual staves, LoRA acts as a regularizer to limit overfitting of the backbone, especially when using small datasets.

Feeding in images to MuSViT directly instead of using pre-computed representations from the frozen encoder allows us not only to adjust the weights of the pretrained model, but also to augment the input data. To find out whether augmentation helps and which augmentation setting to choose for further experiments, we compare models trained with \textit{light} and \textit{strong} augmentations, as well as with no augmentation. (For comparison, we also train Zeus with \textit{light} augmentation; its \textit{strong} augmentation run is the one from Experiment 0b.)

\begin{table}[t]
  \centering
  \caption{MuSViT+Zeus, fine-tuned with LoRA for 300 epochs; Zeus is trained from scratch for 600 epochs. Different levels of image augmentation. Reporting test SER (\%).}
  \label{tab:exp-augment}
  \begin{tabular}{lcccccc}
    \toprule
    & \multicolumn{3}{c}{MuSViT+Zeus (LoRA)} & \multicolumn{3}{c}{Zeus} \\
    \cmidrule(lr){2-4} \cmidrule(lr){5-7}
    Augmentation & Dolores & OmniOMR & OLiMPiC & Dolores & OmniOMR & OLiMPiC \\
    \midrule
    None   & 19.14 & 20.76 & 16.43 & -- & -- & -- \\
    Light  & \textbf{19.08} & \textbf{20.14} & \textbf{11.58} & \textbf{14.70} & \textbf{23.53} & 16.99 \\
    Strong & 37.35 & 25.12 & 12.48 & 16.52 & 25.45 & \textbf{14.94} \\
    \bottomrule
  \end{tabular}
\end{table}

\textbf{Findings.} \Cref{tab:exp-augment} shows us that for MuSViT+Zeus, the best results were achieved when using \textit{light} augmentation. Using the \textit{strong} augmentation from the original Zeus, on the other hand, hurts us a lot: the SER rises from 19.08 to 37.35 on Dolores and from 20.14 to 25.12 on OmniOMR.

To find out why the \textit{strong} augmentation worsens the results so much, we consider two explanations. The first is that the augmentation distorts the images too much. It was designed to make clean synthetic data look as if they were printed and scanned. However, when there is enough handwritten and scanned data in the training set, applying the \textit{strong} augmentation only adds distortions to images that are already noisy, and the model learns less from them. To test this, we look at the retrained Zeus with the \textit{light} augmentation. The \textit{light} augmentation is better for Zeus as well on both handwritten test sets: the SER drops from 16.52 to 14.70 on Dolores and from 25.45 to 23.53 on OmniOMR, and OMR-NED from 16.21 to 15.01 and from 39.81 to 38.15. The only exception is the scanned OLiMPiC, where the \textit{light} augmentation is worse (16.99 vs.\ 14.94 SER, 25.08 vs.\ 23.28 OMR-NED). This is expected for OLiMPiC: its training data are clean synthetic renderings, while its test set consists of real scans, and the \textit{strong} augmentation is what brings the synthetic images closer to the scans. The Zeus experiment therefore supports the first explanation.

The first explanation alone, however, does not account for how large the drop is for MuSViT+Zeus. For Zeus, the \textit{strong} augmentation costs only 1.8 SER points on Dolores and 1.9 on OmniOMR, while for MuSViT it costs 18.3 and 5.0 points. The second explanation is that the \textit{strong} augmentation breaks the MuSViT backbone: the augmented images are too far from the score pages MuSViT saw during pre-training, so its features become less useful. Zeus, trained from scratch, has no such prior to break, which would explain why the gap between the \textit{light} and \textit{strong} augmentation is much larger for MuSViT+Zeus than for Zeus.

For the small gap between \textit{light} and no augmentation for MuSViT+Zeus: as MuSViT has been pre-trained on a large collection of score pages, the encoder is presumably already robust to the mild visual variations that \textit{light} augmentation introduces, so the augmentation brings little additional benefit. From now on, we will use the \textit{light} augmentation in further experiments.

\subsection{Experiment 3: LoRA vs.\ full fine-tuning}
\label{sec:exp-lora}

We compare LoRA with the settings of the MuSViT authors (rank 8, $\alpha{=}16$, dropout 0.1, learning rate $3\cdot10^{-4}$) with full fine-tuning (learning rate $10^{-5}$), both as described in \cref{sec:finetuning}. Again, we train on all three datasets (Dolores, OmniOMR, and OLiMPiC).

\begin{table}[t]
  \centering
  \caption{Fine-tuning method: full vs. LoRA. Reporting test SER (\%).}
  \label{tab:exp-lora}
  \begin{tabular}{lccc}
    \toprule
    Fine-tuning & Dolores & OmniOMR & OLiMPiC \\
    \midrule
    LoRA (rank 8) & 19.08 & 20.14 & 11.58 \\
    Full          & \textbf{11.76} & \textbf{16.55} & \textbf{9.02} \\
    \bottomrule
  \end{tabular}
\end{table}

\textbf{Findings.} \Cref{tab:exp-lora} shows that, unlike in the experiments of the MuSViT authors, LoRA is clearly worse than full fine-tuning on all three test sets: by 7.3 points on Dolores, 3.6 on OmniOMR and 2.6 on OLiMPiC. We believe this may be because our setting differs from theirs in two ways: we use a different recurrent decoder and train on more varied data, mixing handwritten and synthetic printed scores. The backbone therefore has to move further from its pre-trained weights than a rank-8 update allows, so the regularization that LoRA provides is unnecessary.

\subsection{Experiment 4: Label smoothing}
\label{sec:exp-ls}

Starting from full fine-tuning (\cref{sec:exp-lora}), we add label smoothing of 0.1 and 0.2 to the cross-entropy
loss. To track early stopping, unlike the previous experiments, these runs are validated after every epoch. The run
without label smoothing is the \emph{Full} run of \cref{tab:exp-lora}.

\begin{table}[t]
  \centering
  \caption{Label smoothing (full fine-tuning). Reporting test SER (\%). Additionally, reporting best epoch and validation SER on OmniOMR: label smoothing 0.1 speeds up convergence, but 0.2 may be stopping too early.}
  \label{tab:exp-ls}
  \begin{tabular}{lccccc}
    \toprule
    Label smoothing & Best epoch & Val.\ SER & Dolores & OmniOMR & OLiMPiC \\
    \midrule
    0.0   & 272 & 14.32 & \textbf{11.76} & 16.55 & 9.02 \\
    0.1 & 219 & 13.67 & 15.08 & \textbf{15.46} & \textbf{7.82} \\
    0.2 & 187 & 13.13 & 16.89 & 15.70 & 8.15 \\
    \bottomrule
  \end{tabular}
\end{table}

\textbf{Findings.} The results in \cref{tab:exp-ls} are mixed. The best model on Dolores is without label smoothing
(11.76 vs.\ 15.08 SER), possibly as an effect of imbalanced dataset sizes; label smoothing of 0.1 is the best on OmniOMR and OLiMPiC, and the performance on the two handwritten datasets is much more balanced (15.08 vs.\ 15.46 SER, compared with
11.76 vs.\ 16.55 without it), which suggests better generalization across the two collections. We therefore use
label smoothing of 0.1 for the final model. Since the three runs were selected at different epochs (272, 219 and
187), part of the differences may also come from the interaction between label smoothing and the training process: while label smoothing of 0.1 improved both performance and convergence speed (epoch 219 vs. 272), increasing it to 0.2 converges even faster (epoch 187) but to a slightly worse local minimum overall, suggesting that training stopped \textit{too} early, though more experiments would be needed to examine these dynamics more thoroughly.

\subsection{Experiment 5: MuSViT vs.\ MuSViT-Light}
\label{sec:exp-light}

\begin{table}[t]
  \centering
  \caption{Comparing the full MuSViT backbone to MuSViT-Light (and best non-MuSViT Zeus: light augmentation, for context): model sizes (number of parameters), and results (test SER reported). For MuSViT+Zeus, the encoder consists of the MuSViT backbone and the adapter (\cref{sec:adapter}).}
  \label{tab:params}
  \begin{tabular}{lrrrr@{\hspace{1.5em}}ccc}
    \toprule
    & \multicolumn{2}{c}{Parameters: Encoder} & Decoder & Total & \multicolumn{3}{c}{Results (SER)} \\
    \cmidrule(lr){2-3}\cmidrule(lr){6-8}
    Model & Backbone & Adapter &  &  & Dolores & OmniOMR & OLiMPiC \\
    \midrule
    Zeus              & \multicolumn{2}{c}{6,395,360} & 620,523   & 7,015,883 & \textbf{14.70} & 23.53 & 16.99 \\
    MuSViT+Zeus       & 88,793,856 & 2,233,600         & 1,073,067 & 92,100,523 & 15.08 & \textbf{15.46} & \textbf{7.82} \\
    MuSViT-Light+Zeus & 23,163,264 & 1,643,776         & 1,073,067 & 25,880,107 & 19.29 & 17.29 & 10.61 \\
    \bottomrule
  \end{tabular}
\end{table}

The full MuSViT+Zeus model has approximately 92\,M parameters, up from 7\,M for Zeus only (\cref{tab:params}). The MuSViT backbone makes up the vast majority of this increase. While it improves performance considerably, could the MuSViT-Light backbone, with approx.\ 23\,M parameters, perhaps work just as well?
We therefore also train MuSViT-Light+Zeus, using the \code{PRAIG/musvit-light} backbone. Both MuSViT variants are trained with the same settings: interpolate
input at 96\,px, full fine-tuning from epoch 20, light augmentation, 0.1 label smoothing, the same training data, and 300 epochs. The model sizes and experiment results are given in \cref{tab:params}.

\textbf{Findings.} 
The full MuSViT+Zeus is better than MuSViT-Light+Zeus on all test sets: by 4.2 SER points on Dolores, 1.8 on
OmniOMR and 2.8 on OLiMPiC.
Compared with Zeus, MuSViT-Light still clearly wins on OmniOMR (17.29 vs.\ 23.53 SER) and OLiMPiC (10.61 vs.\ 16.99),
but it falls behind on Dolores (19.29 vs.\ 14.70 SER). The light variant
is a reasonable choice when there is strong pressure to minimize the size of the deployed model, but the full MuSViT gives the best results.

\section{Discussion and conclusions}
\label{sec:conclusion}

\begin{table}[t]
  \centering
  \caption{Main results on the test sets, both test SER and OMR-NED in \% (lower is better for both). Training on one NVIDIA L4. Zeus was trained for 600 epochs, MuSViT+Zeus for 300 epochs.}
  \label{tab:main}
  \begin{tabular}{lccccccc}
    \toprule
    & \multicolumn{2}{c}{Dolores} & \multicolumn{2}{c}{OmniOMR} & \multicolumn{2}{c}{OLiMPiC} & \\
    \cmidrule(lr){2-3} \cmidrule(lr){4-5} \cmidrule(lr){6-7}
    Model & SER & OMR-NED & SER & OMR-NED & SER & OMR-NED & Training time \\
    \midrule
    Zeus & \textbf{14.70} & 15.01 & 23.53 & 38.15 & 16.99 & 25.08 & 48\,h \\
    MuSViT-Light+Zeus & 19.29 & 16.59 & 17.29 & 30.35 & 10.61 & 17.31 & 24\,h \\
    \textbf{MuSViT+Zeus} & 15.08 & \textbf{12.94} & \textbf{15.46} & \textbf{27.61} & \textbf{7.82} & \textbf{12.92} & 29\,h \\
    \bottomrule
  \end{tabular}
\end{table}

\Cref{tab:main} compares the best MuSViT+Zeus model (full fine-tuning, light augmentation, label smoothing 0.1) with the Zeus model alone and MuSViT-Light+Zeus. In addition to SER, which we used to compare results between individual experiments, we also compute the OMR-NED evaluation metric, which gives a better idea of the edit distance in terms of the final representation, MusicXML, rather than just the LMX encoding, and is thus a more broadly comparable and relevant number.

MuSViT+Zeus is better on OmniOMR and the scanned
OLiMPiC, in both metrics. On Dolores, Zeus reaches a slightly lower SER (14.70 vs.\ 15.08), but MuSViT+Zeus is
still better in OMR-NED (12.94 vs.\ 15.01). The gain is largest on OmniOMR (8.1 SER and 10.5 OMR-NED points) and on
the scanned OLiMPiC (9.2 SER and 12.2 OMR-NED points), where the SER drops by 34\,\% and 54\,\% relative.
We attribute the difference between the three test sets to how close each is to its training data. Dolores provides
most of the handwritten training data, and its default split shares manuscripts between training and test, so a model
trained from scratch already fits it well. OmniOMR has only 695 training staves selected for visual and musical
diversity, and the OLiMPiC models are trained on synthetic images only but tested on real scans. In both cases, the
test data differ from what the model sees in training, and this is where pre-training MuSViT on millions of real
score pages helps the most. On OLiMPiC, part of the gain comes from the light augmentation, which suits the synthetic
OLiMPiC training data worse than the strong one (\cref{sec:exp-augment}). Even against Zeus with the strong
augmentation (14.94 SER), however, MuSViT+Zeus is better by 7.1 points.

Note that OMR-NED is consistently higher than SER, reflecting the well-known phenomenon in OMR that a mistake in certain tokens such as clefs or key signatures propagates across multiple other symbols~\citep{byrd2015testbed}. Dolores is an interesting exception: here, apparently, the music itself is straightforward enough (see~\citealp{torras2026musicorpus}) that in most settings, some errors in LMX output do not impact the final encoding at all. (However, within each dataset, SER and OMR-NED correlate, justifying the choice of SER for comparing experiment results across datasets.)

Fine-tuning the larger model is not slower: MuSViT+Zeus has about $13\times$ more parameters than Zeus
(\cref{tab:params}), but it reaches its results in 300 epochs and 29\,h, compared with 600 epochs and 48\,h for Zeus
on the same GPU.

\paragraph{Conclusions.}
We present new state-of-the-art results for optical music recognition on real-world handwritten notation that take advantage of recently released resources. We fully expect these results to be superseded soon. The most straightforward path to improvement leads through combining more datasets: FMT, Mozarteum, Polish Scores \citep{penarrubiaMusvitFoundationModel2026} or the CollabScore dataset of Debussy's music \citep{rigaux2026collabScore}, though work will have to be done to adapt these datasets to the MusiCorpus standard, so that they are compatible with Dolores, OmniOMR, and OLiMPiC. In the meantime, our experiments serve as a reasonable baseline for OMR on realistic handwritten data, as well as a contribution towards best practices of leveraging the incredible distillation of the nearly ten million pages available on IMSLP through the publicly available MuSViT foundational model for sheet music. We look forward to whatever smart ideas may help OMR improve on our results further.

\bibliographystyle{unsrtnat}
\bibliography{references}

\end{document}